# Beyond Language Comprehension: Evaluating Linguistic and Literary Competence of Large Language Models in Punjabi Using UGC-NET Examinations

**Gurpreet Singh Lehal**

Punjabi University, Patiala, India (Professor, Retired)
*Present address:* International Institute of Information Technology, Hyderabad, India
**Correspondence:** gslehal@gmail.com

## Abstract

Existing Indic benchmarks primarily evaluate language understanding and general knowledge, with limited attention to the literature and culture of individual languages. This study evaluated five large language models (LLMs) under closed-book conditions on 745 questions from five UGC-NET Punjabi examinations conducted between 2023 and 2026, using the official answer keys for automated scoring. Claude achieved the highest accuracy in every examination (91.9–95.3%) and, alone or jointly, in every unit of the UGC Punjabi syllabus, while Sarvam had the lowest (66.9–70.5%). The ranking remained stable across examinations, and all five models exceeded the unreserved Junior Research Fellowship (JRF) cutoff each time. Performance diverged sharply by content: accuracy was 84–93% on Punjabi linguistics and reading comprehension but 48–91% on literature, culture and other subject knowledge, which accounted for most errors. Inter-model agreement and self-assessed difficulty proved useful indicators of answer reliability. In a follow-up on the 42 most difficult Paper II questions, web search improved all five models, and the sources they cited flagged probable errors in two official answer keys. To the best of our knowledge, this is the first comprehensive evaluation of LLMs on complete UGC-NET Punjabi examinations with syllabus-unit-wise and search-enabled analyses. The methodology can be extended to other languages and disciplines.

## 1. Introduction

Punjabi is a major Indo-Aryan language spoken in India, Pakistan and by a large diaspora across the world. Written primarily in Gurmukhi in India and Shahmukhi in Pakistan, it has a rich literary heritage comprising Gurbani, Sufi poetry, medieval folk literature and modern poetry, fiction and drama. Despite considerable progress in Punjabi language technologies, the language remains relatively underrepresented in multilingual datasets and LLM benchmarks. Most existing benchmarks focus on general language understanding rather than knowledge of the literature, literary history, linguistics and culture associated with individual languages. An LLM may comprehend a Punjabi passage but may not be able to identify the author of a Punjabi novel, the geographical regions associated with Punjabi dialects or the characters of well-known literary works. Thus, literary competence needs to be evaluated in addition to language comprehension.

For this purpose, five UGC-NET Punjabi examinations conducted between June 2023 and January 2026 were selected to evaluate five LLMs. An automated framework was developed for preparing question datasets in image and Unicode formats and evaluating the models through their respective APIs using official answer keys. Besides comparing overall performance and consistency across examinations, the study examines performance across question formats and syllabus units, inter-model agreement, self-assessed difficulty and the impact of external web search.

The study addresses four research questions: (i) How accurate and consistent are the LLMs across examinations? (ii) How does their performance vary across papers, question formats and syllabus units? (iii) Can inter-model agreement and self-assessed difficulty serve as indicators of answer reliability? (iv) To what extent can external web search compensate for limitations in their internal knowledge?

## 2. Related Work

A number of benchmarks have been developed to evaluate the knowledge, language understanding and reasoning capabilities of LLMs. MMLU [1], BIG-bench [2] and MMMU [3] cover different academic and professional domains, while XQuAD [4] evaluates cross-lingual reading comprehension. Among benchmarks for Indian languages, IndicGLUE [5] and IndicXTREME [6] focus on language understanding tasks, whereas IndicGenBench [7] and Indic QA [8] evaluate generation and question answering capabilities. However, benchmarks based on translated English datasets do not necessarily assess knowledge of the literature and culture associated with individual languages. More recent benchmarks such as MILU [9], SANSKRITI [10] and DRISHTIKON [11] incorporate Indian linguistic or cultural content, while PARIKSHA [12] investigates human–LLM evaluator agreement on multilingual and multicultural data. BhashaBench V1 [13] evaluates LLMs using domain-specific examination questions in English and Hindi.

Several studies have used competitive and academic examinations for evaluating LLMs. IndicParam [14] evaluated twenty LLMs on more than 13,000 UGC-NET questions from eleven low- and extremely low-resource Indian languages, but did not include Punjabi. The highest average accuracy reported in IndicParam was 58% for Gemini 2.5, followed by GPT-5 (45%) and DeepSeek-V3.2 (43%). ParamBench [15] uses graduate-level questions in Hindi. Neogi and Mukhopadhyay [16] evaluated seven LLMs on 1,100 UGC-NET questions in Library and Information Science (LIS); baseline accuracy ranged from 66.8% (Sarvam-M) to 93.6% (Gemini 2.5 Pro), and retrieval-augmented generation (RAG) over a curated corpus of open educational resources improved every model, most markedly Sarvam-M. Similar evaluations have been carried out using Indian legal examinations [17], where frontier models cleared historical cutoffs on objective papers but not on long-form answers, and Tamil linguistic questions [18].

Though considerable work has been carried out on evaluating LLMs for Indian languages, relatively little work has been reported on their literary competence in Punjabi. The present study addresses this gap through complete UGC-NET Punjabi examinations, a unit-wise analysis based on the UGC syllabus and comparison of closed-book and search-enabled performance.

# 3. UGC-NET as an Evaluation Benchmark

The University Grants Commission National Eligibility Test (UGC-NET), conducted twice a year by the National Testing Agency (NTA), determines eligibility for appointment as Assistant Professor, for the award of the Junior Research Fellowship (JRF) and, since the June 2024 cycle, for admission to PhD programmes. Punjabi is one of 83 subjects (subject code 024). Candidates take two papers in a single three-hour computer-based session comprising 150 four-option multiple-choice questions, each carrying two marks, with no negative marking. Paper I consists of 50 questions on teaching and research aptitude, common to all subjects and covering areas such as reading comprehension, logical reasoning, data interpretation and the higher education system. Paper II consists of 100 subject-specific questions at postgraduate level. For Punjabi, its ten-unit syllabus extends from Gurbani, Bhakti and Sufi poetry, qissa and var through modern poetry, fiction, drama and folklore to literary theory, linguistics and research methodology, and includes prose passages with comprehension questions.

UGC-NET Punjabi questions are framed in Punjabi by subject experts at postgraduate level. The final answer keys provide a uniform basis for scoring without using another LLM as a judge. Successive examinations enable assessment of consistency, while Paper I and Punjabi passage-based questions provide a basis for comparing general aptitude and reading comprehension with literary knowledge. Qualifying cutoffs provide an indicative comparison with human performance.

# 4. Materials and Methods

Five UGC-NET Punjabi examinations, from the June 2023, December 2023, August 2024, June 2025 and December 2025 cycles, and their NTA final answer keys were used; the December 2025 cycle examination was held in January 2026. After excluding five questions dropped by NTA (Paper I Q16 in June 2023 and Q7 and Q26 in August 2024; Paper II Q134 and Q137 in December 2023), 745 questions were retained: 247 in Paper I (English) and 498 in Paper II (Gurmukhi). Question images were converted into Unicode text using Claude Opus 5.5 (Anthropic) as the OCR engine and checked manually against the question images. Where NTA accepted multiple options, any accepted option was scored as correct. The author assigned each Paper II question from Q51 to Q140 to one of the ten units of the UGC Punjabi syllabus in force since June 2019, placing medieval and modern prose in Unit IV and questions on diaspora literature, translation and research methodology in Unit X; the ten passage-based questions (Q141–Q150) of each paper were grouped as reading comprehension. Paper II questions were also classified into six question formats. Five LLMs were evaluated: Claude Fable 5.2, Gemini-4 Hydrogen and ChatGPT-Astra 6.2 (proprietary), DeepSeek V4 Pro (open-weight) and Sarvam-105B (developed for Indian languages); model identifiers and settings are given in Appendix A.3. The three multimodal models received both the question image and Unicode text, whereas DeepSeek and Sarvam, whose APIs accept text only, received Unicode text only.

A Python-based framework with a Streamlit interface was developed to automate evaluation through the respective model APIs (Figure 1). Each question was submitted independently using a common prompt (Appendix A.1). The framework recorded the selected answer, self-assessed difficulty on a five-point scale, response time and token consumption.

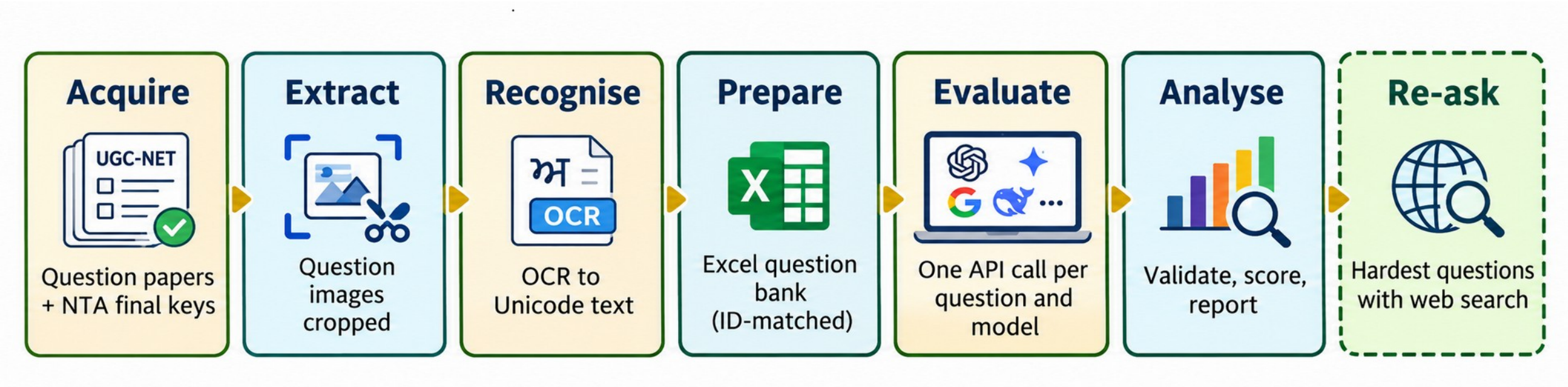

**Figure 1.** Evaluation workflow, from source papers to scored results, and the search-enabled follow-up on the hardest questions.

Each model answered every question once, zero-shot, without web search. In an exploratory follow-up, 42 difficult Paper II questions (14 missed by all models and 28 answered correctly by only one) were resubmitted through the chat interfaces with web search enabled (Appendix A.2) and compared with the closed-book responses and official keys. For two of these questions, December 2025 Q97 and Q98, the official key was visible in the follow-up input; their closed-book results were therefore retained in all follow-up counts.

Accuracy is reported with 95% Wilson confidence intervals. Variation across examinations was assessed using the chi-square test. Overall and pairwise differences between models were assessed using Cochran’s Q and exact McNemar tests, respectively, with Holm correction. Inter-model agreement was assessed using Cohen’s and Fleiss’ $\kappa$. Self-assessed difficulty was evaluated using AUROC and risk–coverage analysis. Syllabus-unit and question-format comparisons were descriptive.

# 5. Results

## 5.1. Overall Performance and Comparison with Cutoffs

**Table 1.** Examination-wise marks and pooled accuracy.

| Model | Jun 2023 /298 | Dec 2023 /296 | Aug 2024 /296 | Jun 2025 /300 | Dec 2025 /300 | Total /1490 | Accuracy |
| --- | --- | --- | --- | --- | --- | --- | --- |
| **Claude** | 274 | 276 | 278 | 286 | 284 | 1398 | 93.8% |
| **Gemini** | 264 | 268 | 268 | 270 | 276 | 1346 | 90.3% |
| **ChatGPT** | 262 | 260 | 268 | 272 | 274 | 1336 | 89.7% |
| **DeepSeek** | 238 | 230 | 224 | 212 | 232 | 1136 | 76.2% |
| **Sarvam** | 210 | 200 | 198 | 202 | 210 | 1020 | 68.5% |

Claude achieved the highest pooled accuracy (93.8%), followed by Gemini (90.3%), ChatGPT (89.7%), DeepSeek (76.2%) and Sarvam (68.5%) (Table 1). This order held in every examination, except that Gemini and ChatGPT, never more than four questions apart, tied once and swapped places once.

Accuracy varied across examinations by at most 3.6 percentage points for all models except DeepSeek (9.2 points). Chi-square tests revealed no statistically significant variation for any model ($p = 0.41–0.94$). DeepSeek was the least stable, falling from 79.9% in June 2023 to 70.7% in June 2025 before recovering to 77.3% in December 2025. For Claude and ChatGPT the two 2023 examinations were the hardest of the five; Claude, for example, scored 91.9% and 93.2% in 2023 against 93.9–95.3% later. Accuracy with 95% confidence intervals for each model and examination is given in Table A2.

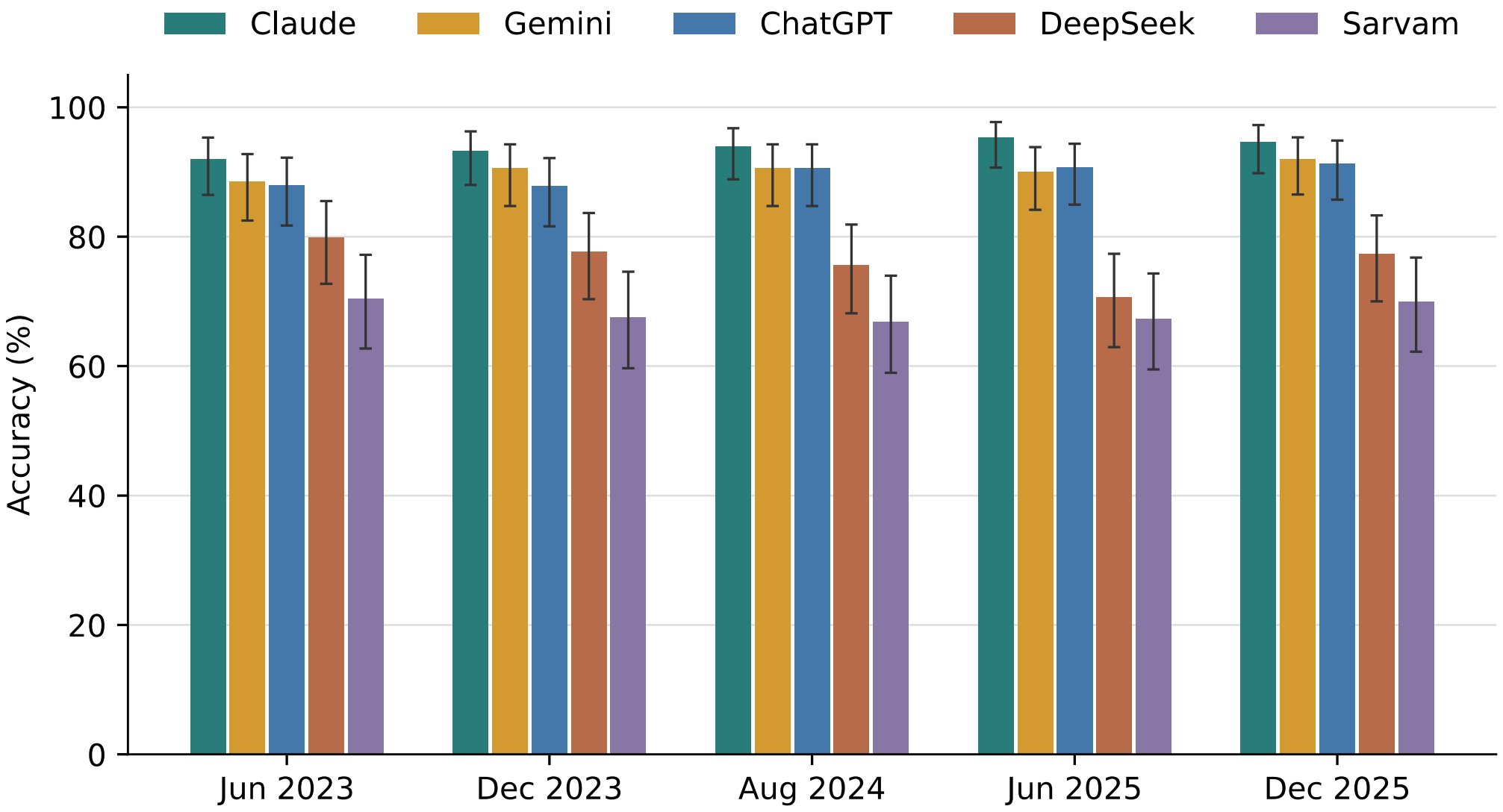

**Figure 2.** Examination-wise accuracy with 95% Wilson confidence intervals.

Although confidence intervals of the frontier models overlap within examinations (Figure 2), exact McNemar tests on all 745 questions showed that Claude outperformed ChatGPT (41 versus 10 discordant correct answers) and Gemini (38 versus 12; both Holm-adjusted $p < 0.001$; Figure 3). ChatGPT and Gemini did not differ significantly (23 versus 28; $p = 0.58$). All frontier models outperformed DeepSeek and Sarvam, and DeepSeek outperformed Sarvam (111 versus 53; adjusted $p < 0.001$). Cochran’s Q test confirmed significant differences both among the five models ($Q = 381.48$, $df = 4$, $p < 10^{-80}$) and among the three frontier models alone ($Q = 21.9$, $df = 2$, $p < 0.001$). Because all models answered the same questions, these paired comparisons are considerably more sensitive than comparisons of accuracy within a single examination. All ten pairwise comparisons are given in Table A3.

All five LLMs exceeded the unreserved JRF cutoffs (176–188 marks out of 300) and Assistant Professor cutoffs (156–166) in every examination (Figure 4). Sarvam’s margin above the JRF cutoff was the smallest (10–34 marks), whereas DeepSeek cleared it by 26–62 marks and the frontier models by 80–100 marks. Only 0.69–1.07% of candidates across all subjects qualified for JRF in these cycles. However, candidate scores may be normalised across shifts, model accuracy excludes dropped questions, and national qualification rates are not Punjabi-specific. The comparison is therefore indicative and does not establish equivalent human percentiles or eligibility.

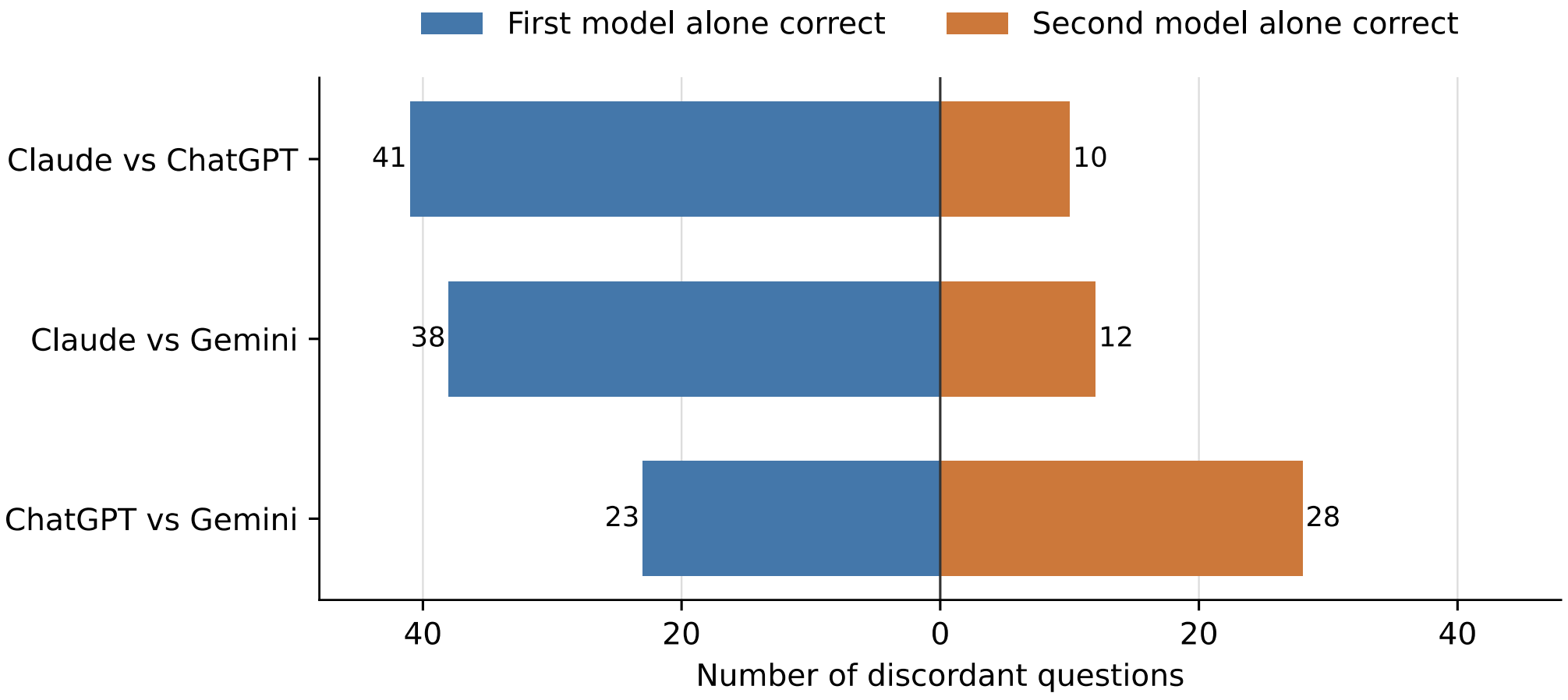

**Figure 3.** Discordant correct answers for pairs of frontier models.

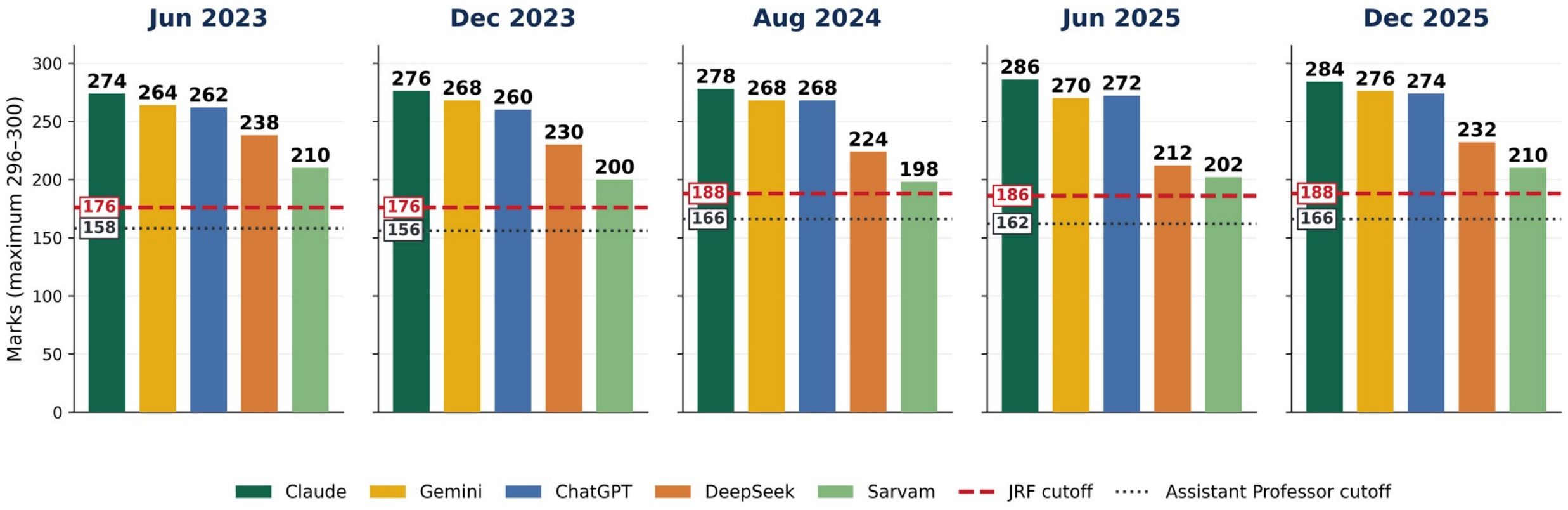

| Cutoff (UR) | Jun 2023 | Dec 2023 | Aug 2024 | Jun 2025 | Dec 2025 |
| --- | --- | --- | --- | --- | --- |
| **JRF** | **176** | **176** | **188** | **186** | **188** |
| **Assistant Professor** | **158** | **156** | **166** | **162** | **166** |

**Figure 4.** UGC-NET marks of each model against the unreserved Punjabi cutoffs (dashed: JRF; dotted: Assistant Professor) in each examination.

## 5.2. Inter-Model Agreement, Reliability and Response Time

The frontier models selected the same option for 91–92% of questions (Cohen’s $\kappa$ = 0.88–0.89), compared with 78–79% for DeepSeek and 68% for Sarvam when paired with a frontier model (Figure 5; overall Fleiss’ $\kappa = 0.71$). The errors of the frontier models were positively correlated ($\varphi$ = 0.56–0.62), whereas the correlation between Claude and Sarvam was relatively low ($\varphi = 0.15$). These differences in error correlation and individual accuracy are relevant to the effectiveness of ensemble voting.

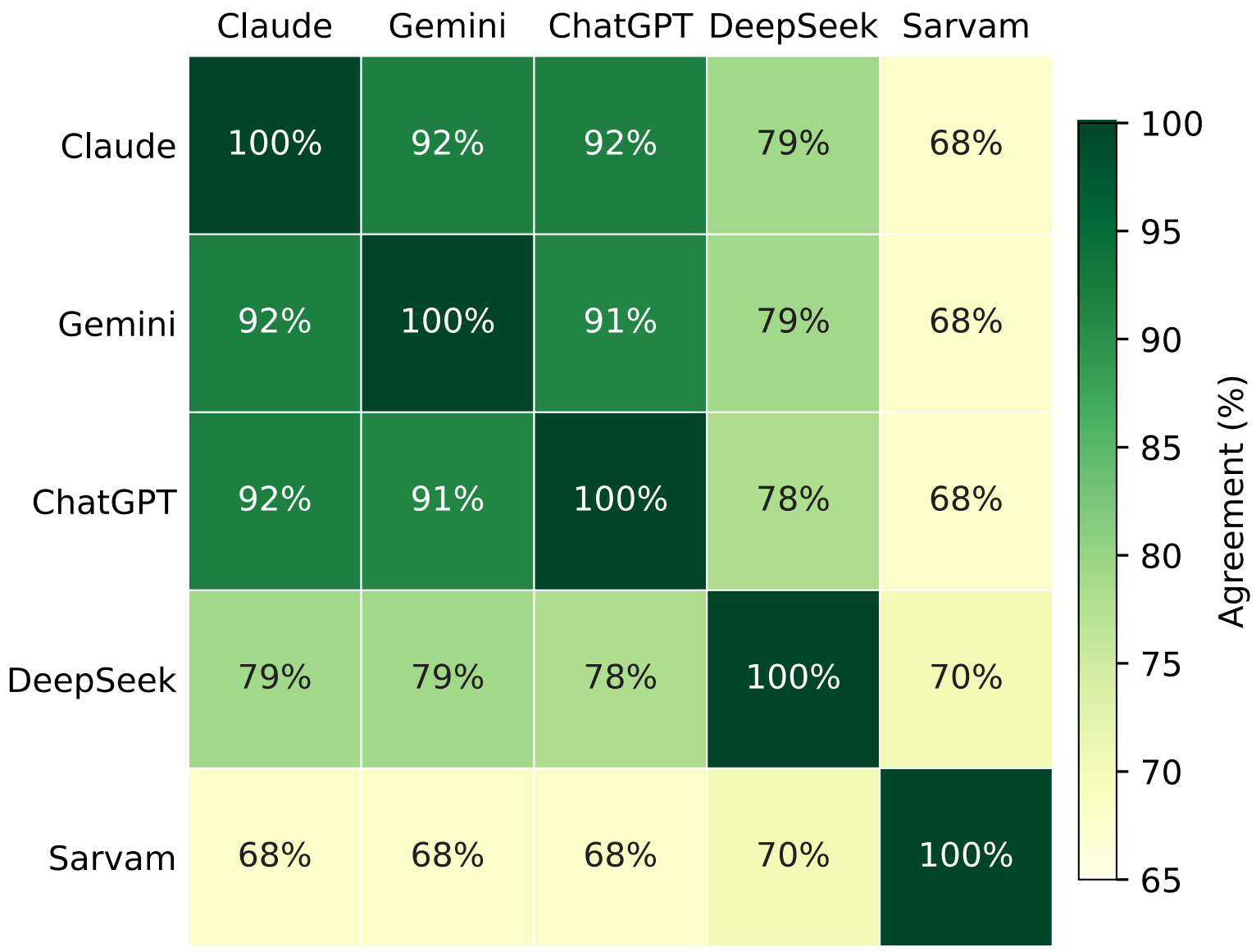

**Figure 5.** Pairwise agreement in answer selection.

Majority voting by the three frontier models (91.8%) or all five (90.5%) did not improve on Claude alone (93.8%). Using self-assessed difficulty did not change this: weighting each vote by six minus the model’s rating, or breaking ties in favour of the option rated easier, raised the three-model vote to 92.3% and the five-model vote to 91.0–91.7%, and adopting the answer of the frontier model that rated a question easiest gave 93.2%. The ratings are therefore more useful for deciding which answers to verify than for combining models. Unanimous answers, however, were highly reliable: 97.4% accurate for the frontier models on 657 questions and 99.1% for all five models on 454 questions, at the cost of coverage (Figure 6). Agreement and voting results for each examination are given in Table A4; the five-model vote selected the option chosen by most models, so a 2–1–1–1 split was decided by the two agreeing models, whereas a question without a two-model majority in the three-model vote, or a 2–2–1 tie in the five-model vote, was counted as incorrect.

At least one model answered 729 questions (97.9%) correctly, so an ideal selector choosing the right model for each question would have outperformed Claude alone (93.8%). Sarvam was the only correct model on 10 questions, nearly as many as Claude (11), indicating that a considerably less accurate model may still possess complementary subject-specific knowledge.

Sixteen questions were missed by all five models, two in Paper I and fourteen in Paper II (Table A1 in Appendix B; four are given in full in Appendix C). On four of them, all five models selected the same incorrect option, including two December 2025 assertion–reason items on literary theory, on which the models agreed that both statements were true but disagreed with the key on whether the reason explained the assertion. The remaining Paper II questions missed by all models largely concerned specific bibliographic or textual facts, such as a translator, an editor, a character, the theme of a play or a dialect term. Of the 29 questions answered correctly by only one model, 28 were in Paper II; they typically concerned translation credits, the views of a named critic, the publication order of several works or the matching of works with years.

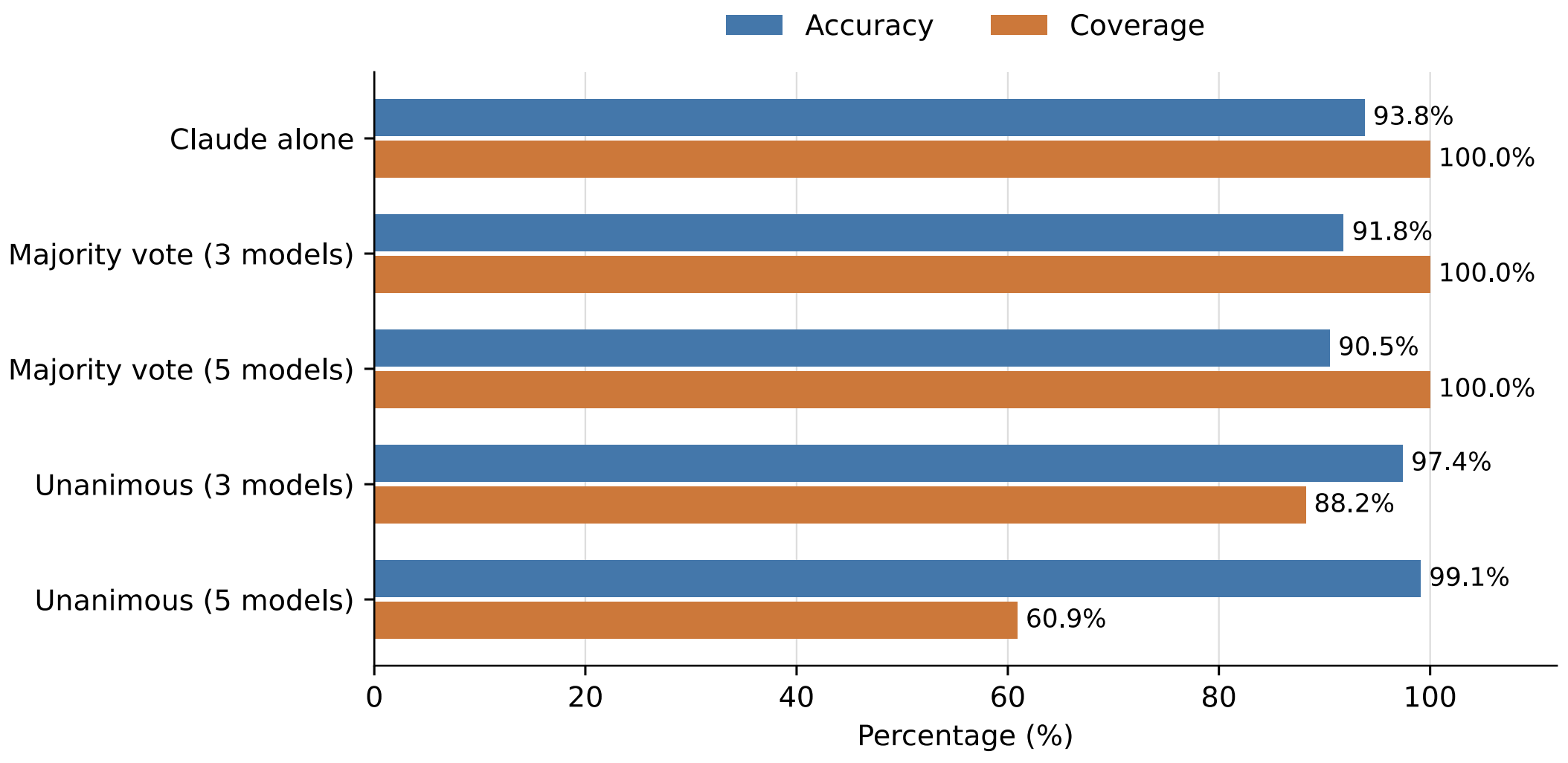

**Figure 6.** Accuracy and coverage of individual prediction, voting and unanimous agreement.

**Table 2.** Self-assessed difficulty as a predictor of errors, and selective answering at a rating of 2 (easy) or below.

| Model | AUROC (difficulty → error) | Mean rating, right / wrong | Coverage at rating ≤ 2 | Accuracy at rating ≤ 2 | Overall accuracy |
| --- | --- | --- | --- | --- | --- |
| **Claude** | 0.88 | 1.81 / 3.37 | 76.0% | 98.9% | 93.8% |
| **ChatGPT** | 0.88 | 1.63 / 3.47 | 76.9% | 97.2% | 89.7% |
| **Gemini** | 0.89 | 1.83 / 3.42 | 71.0% | 98.5% | 90.3% |
| **DeepSeek** | 0.76 | 1.65 / 2.50 | 72.6% | 85.4% | 76.2% |
| **Sarvam** | 0.79 | 1.95 / 3.02 | 49.0% | 92.6% | 68.5% |

Accuracy declined with self-assessed difficulty for every model (Table 2; the full distribution of ratings is given in Table A5), and every model rated its incorrect answers as more difficult, on average, than its correct ones. Frontier-model ratings predicted errors better (AUROC 0.88–0.89) than DeepSeek’s (0.76). Used as an abstention rule, the ratings offer a practical trade-off: Claude was 98.9% accurate on the 76.0% of questions it rated easy or very easy, and Gemini 98.5% accurate on 71.0%. On the 332 questions that all five models rated easy or very easy, the frontier models were always correct, whereas DeepSeek missed three and Sarvam thirteen. DeepSeek rated only 17 questions as difficult and was wrong on 20 of the 330 it rated very easy, while Sarvam rated 318 questions as moderate and answered fewer than half of them correctly. Moreover, the 16 questions missed by all models had a mean rating of only 2.95, lower than the 3.33 of the questions answered correctly by only one model, indicating that the models do not recognise all their blind spots. Self-assessed difficulty is therefore a useful warning signal rather than a calibrated probability of correctness.

**Table 3.** Median (mean) response time in seconds per question in each examination, and median time on correct and incorrect answers.

| Model | Jun 2023 | Dec 2023 | Aug 2024 | Jun 2025 | Dec 2025 | Right / wrong |
|---|---|---|---|---|---|---|
| **Claude** | 1.7 (3.1) | 1.5 (2.7) | 2.7 (3.7) | 2.6 (4.0) | 2.7 (4.2) | 2.4 / 6.9 |
| **ChatGPT** | 5.2 (6.9) | 4.6 (5.9) | 2.7 (4.0) | 3.4 (4.6) | 3.2 (4.8) | 3.5 / 8.6 |
| **Gemini** | 9.9 (40.3) | 19.1 (57.9) | 24.3 (197.8) | 20.1 (39.6) | 9.9 (28.8) | 14.2 / 21.0 |
| **DeepSeek** | 11.7 (35.5) | 16.2 (34.5) | 9.9 (20.2) | 11.9 (50.7) | 6.9 (23.1) | 7.8 / 27.3 |
| **Sarvam** | 9.2 (11.2) | 12.5 (13.9) | 7.0 (8.5) | 23.5 (30.6) | 6.8 (7.7) | 7.5 / 13.6 |

All models took longer on incorrect answers (Mann–Whitney $p < 0.001$); the gap was largest for DeepSeek, whose median response time rose from 7.8 s on correct to 27.3 s on incorrect answers, indicating an association between response time and correctness. Claude was the fastest model (median 1.5–2.7 s per question), followed by ChatGPT (2.7–5.2 s), whereas Gemini, DeepSeek and Sarvam took several times longer and had long upper tails (Table 3, Figure 7). Gemini’s August 2024 mean is dominated by one response of 20,190 s and one of 1,013 s, probably due to queueing or retries rather than computation; without them it falls to 57.2 s. DeepSeek and Sarvam used the fewest input tokens, since they received text only, but by far the most output tokens, mostly for reasoning: about 1.34 and 2.08 million over the five examinations, against 0.14 million for Claude and 0.04 million for ChatGPT. Because tokenisation, the accounting of reasoning tokens, input modalities and provider infrastructure differ, these figures do not represent a comparison of cost. When wrong, DeepSeek and Sarvam favoured option 1 (Sarvam in 82 of 235 incorrect answers against about 62 expected; DeepSeek in 58 of 177 against about 47), a tendency also visible, though weaker, in the frontier models (Claude 16 of 46, ChatGPT 22 of 77, Gemini 21 of 72). Option 1 was the key for 177 of the 745 questions; in assertion–reason items it is also the strongest claim, that both statements are true and the reason explains the assertion.

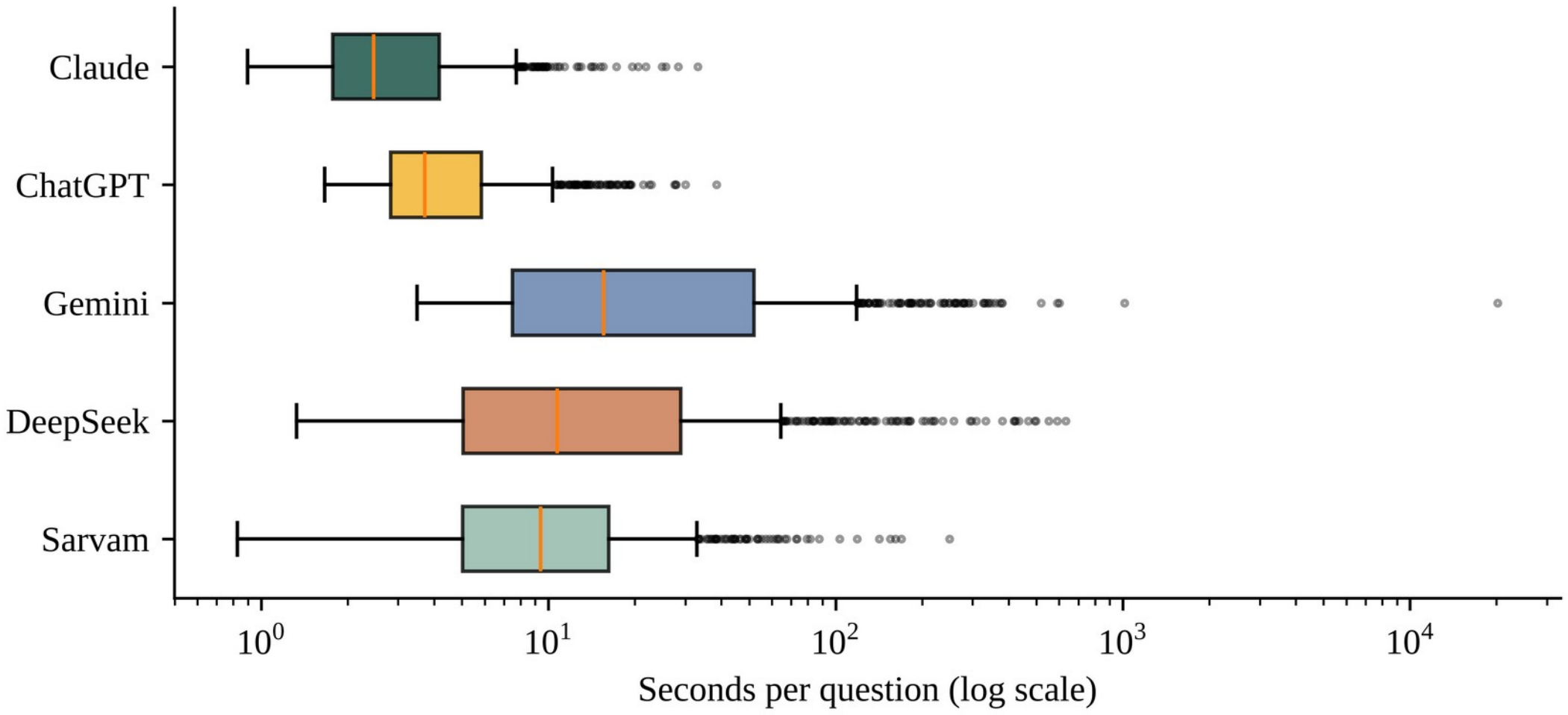

**Figure 7.** Distribution of response time per question for each model (log scale), five examinations together.

## 5.3. Performance by Paper, Syllabus Unit and Question Format

Paper I was effectively saturated: the five models answered 95.1–98.4% of its questions correctly and differed by at most eight questions. Of the 607 errors made by the five models, 574 (94.6%) occurred in Paper II, where accuracy ranged from 91.6% (Claude) to 55.2% (Sarvam) (Figure 8); the difference between these two models was eight questions in Paper I but 181 in Paper II. A general-aptitude paper in English therefore reveals little about a model’s competence in Punjabi.

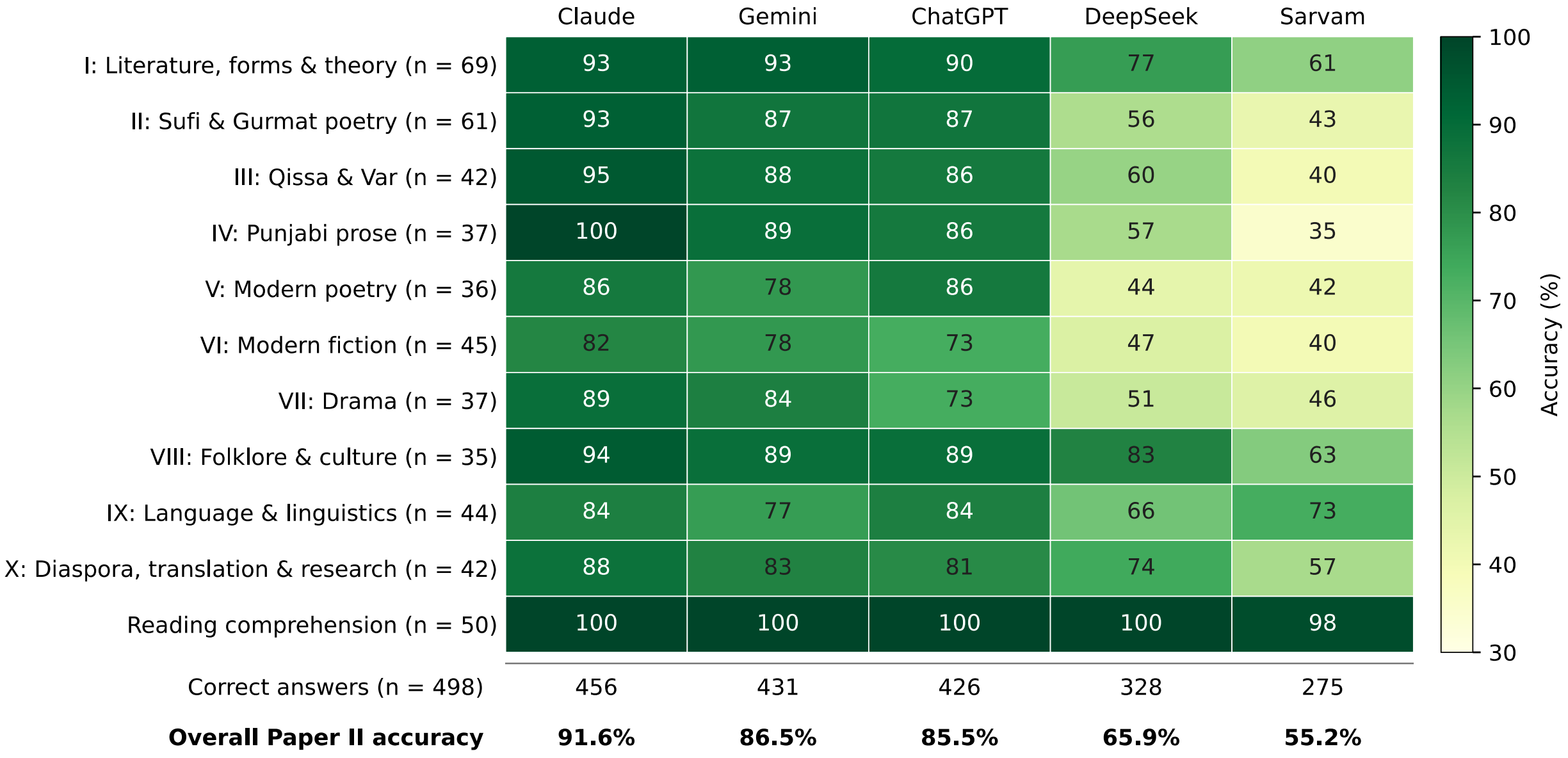

| | Claude | Gemini | ChatGPT | DeepSeek | Sarvam |
| --- | --- | --- | --- | --- | --- |
| I: Literature, forms & theory (n = 69) | 93 | 93 | 90 | 77 | 61 |
| II: Sufi & Gurmat poetry (n = 61) | 93 | 87 | 87 | 56 | 43 |
| III: Qissa & Var (n = 42) | 95 | 88 | 86 | 60 | 40 |
| IV: Punjabi prose (n = 37) | 100 | 89 | 86 | 57 | 35 |
| V: Modern poetry (n = 36) | 86 | 78 | 86 | 44 | 42 |
| VI: Modern fiction (n = 45) | 82 | 78 | 73 | 47 | 40 |
| VII: Drama (n = 37) | 89 | 84 | 73 | 51 | 46 |
| VIII: Folklore & culture (n = 35) | 94 | 89 | 89 | 83 | 63 |
| IX: Language & linguistics (n = 44) | 84 | 77 | 84 | 66 | 73 |
| X: Diaspora, translation & research (n = 42) | 88 | 83 | 81 | 74 | 57 |
| Reading comprehension (n = 50) | 100 | 100 | 100 | 100 | 98 |
| Correct answers (n = 498) | 456 | 431 | 426 | 328 | 275 |
| **Overall Paper II accuracy** | **91.6%** | **86.5%** | **85.5%** | **65.9%** | **55.2%** |

**Figure 8.** Accuracy (%) of the five LLMs in Paper II by UGC syllabus unit (n = number of questions), with overall correct answers and accuracy in Paper II.

Claude achieved the highest accuracy, alone or jointly, in every unit of the UGC syllabus (Figure 8). It led outright in seven units and tied with Gemini in Unit I (93%), with ChatGPT in Units V (86%) and IX (84%), and with three other models in reading comprehension (100%). Its margin over the next-best model was largest in Punjabi prose (Unit IV), where it answered all 37 questions correctly against 89% for Gemini, and in qissa and var (Unit III; 95% against 88%). The largest differences between models were in units requiring recall of literary facts: in Punjabi prose, Claude scored 100% and Sarvam 35%; in qissa and var, 95% and 40%; and in Sufi and Gurmat poetry (Unit II), 93% and 43%. Modern fiction (Unit VI) was the weakest unit for Claude (82%) and, together with drama (Unit VII), for ChatGPT (73%); Gemini was weakest in language and linguistics (Unit IX, 77%) and DeepSeek in modern poetry (Unit V, 44%). DeepSeek and Sarvam performed comparatively better in folklore and culture (Unit VIII; 83% and 63%) and in language and linguistics (66% and 73%), while all five models scored 98–100% in reading comprehension. Following IndicParam [14], accuracy ranged from 84% to 93% on the 94 questions on language, linguistics and reading comprehension, but from 48% to 91% on the 404 questions on literature, culture and other subject knowledge; the gap between the two groups was about 1 percentage point for Claude, 4 for Gemini, 9 for ChatGPT, 22 for DeepSeek and 38 for Sarvam. Since several units contain only a few questions per examination, the unit-level figures should not be interpreted as precise estimates of competence in an entire unit of the syllabus.

Single-answer questions, which mostly ask for an author, a work or a date, were the most difficult format for every model except Sarvam, whose lowest accuracy was on matching questions (40%); Claude answered 87% of single-answer questions correctly and Sarvam 45% (Table 4). Chronological-ordering and matching questions were answered at 88–97% by the frontier models but at only 40–70% by DeepSeek and Sarvam, since a single incorrect association invalidates the entire option. Assertion–reason items were answered at 88–92% by the frontier models.

**Table 4.** Paper II accuracy (%) by question format, five examinations together.

| Format | n | Claude | ChatGPT | Gemini | DeepSeek | Sarvam |
|---|---|---|---|---|---|---|
| **Single answer** | 208 | 87 | 80 | 79 | 54 | 45 |
| **Multiple statements** | 95 | 93 | 86 | 85 | 73 | 62 |
| **Assertion–reason** | 24 | 88 | 88 | 92 | 79 | 75 |
| **Chronological order** | 56 | 96 | 89 | 93 | 70 | 54 |
| **Match the lists** | 65 | 97 | 88 | 94 | 60 | 40 |
| **Passage** | 50 | 100 | 100 | 100 | 100 | 98 |

## 5.4. Impact of External Web Search

With web search enabled, all five LLMs improved on the 42 re-asked questions (Table 5, Figure 9), with Gemini benefiting the most, followed by ChatGPT and Claude. DeepSeek and Sarvam gained only one correct answer each in net terms; DeepSeek searched but reported 39 of its 42 answers as ‘could not be verified’. Search also resulted in some previously correct answers being changed to incorrect ones, particularly for Sarvam (nine). Claude retained the highest total (1408 marks). Twenty-eight of the 42 questions were answered correctly by at least one model with search: 8 of the 14 questions missed by all models and 20 of the 28 single-model questions. The error reduction rates of DeepSeek and Sarvam (2–3%) were considerably lower than the gains reported for curated retrieval in the LIS study [16], although the protocols differ.

**Table 5.** Effect of external web search on the 42 hardest Paper II questions.

| Model | Correct before | Correct after | Gained / lost | Error reduction | Total marks before → after |
|---|---|---|---|---|---|
| Gemini | 4 | 18 | 17 / 3 | 36.8% | 1346 → 1374 |
| ChatGPT | 3 | 12 | 10 / 1 | 23.1% | 1336 → 1354 |
| Claude | 10 | 15 | 10 / 5 | 15.6% | 1398 → 1408 |
| DeepSeek | 1 | 2 | 2 / 1 | 2.4% | 1136 → 1138 |
| Sarvam | 10 | 11 | 10 / 9 | 3.1% | 1020 → 1022 |

Error reduction rate [16] = (errors before search − errors after search) / errors before search. December 2025 Q97 and Q98 retain their examination result (Section 4) and are not listed in Table A1.

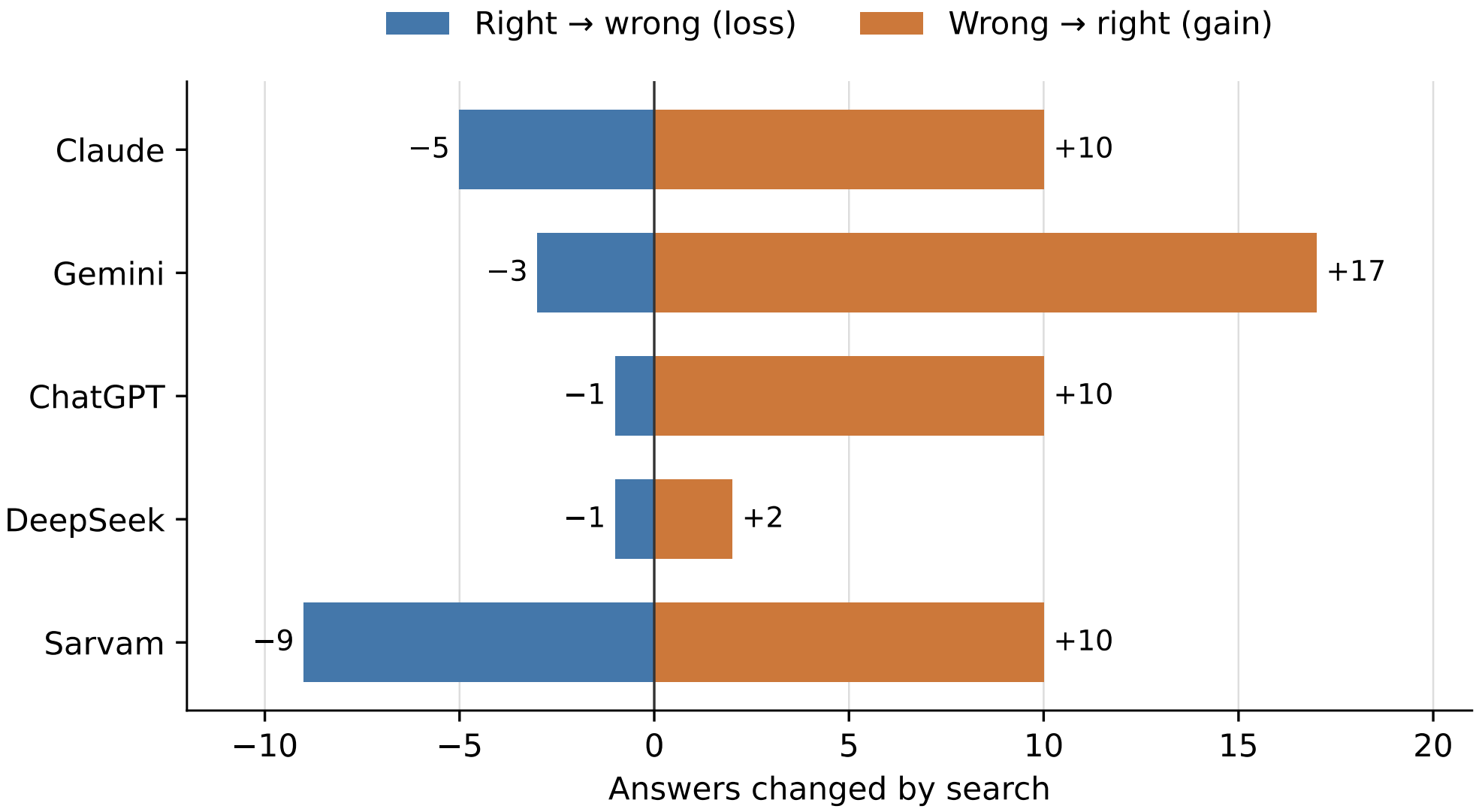

**Figure 9.** Answers changed by web search on the 42 re-asked questions: from incorrect to correct (gain) and from correct to incorrect (loss).

Search was most effective for facts recorded in accessible online sources. For December 2025 Q82, on the authorship of ‘Bani: Kendar Vikendar’ (Appendix C.2), four models cited library catalogues, an archive listing, a university syllabus and the publisher’s pages, whereas Claude found no matching record and declined to name an author rather than guess. For June 2023 Q68, all five models found that ‘Yadan Ganji Bar Dian’ is by Harkirat Singh, in Punjabi University’s publication catalogue, Punjabi Wikipedia and an online poetry archive. For December 2023 Q51, Punjabi Wikipedia, citing a textbook of linguistics by Prem Prakash Singh, states that the speech above Bathinda is called utar and that below Faridkot hithar, the keyed option, and three models found it. For December 2023 Q65 (Appendix C.1), the full text of Waryam Sandhu’s story ‘Jamraud’ is available online, and four models identified Amar Singh as its central character. Claude also found the publication years of Jagbir Singh’s books (June 2025 Q124) and of novels by Swaran Chandan and Darshan Dhir (December 2025 Q129).

Locating the relevant page was not always sufficient. For December 2023 Q58, on which all five models had chosen the same incorrect name in the main evaluation, only Claude read the full text of Nand Lal Noorpuri’s poem ‘Mazdoor’, in which the mother calls their son Prakash, the keyed answer; Gemini and Sarvam reached the same page but not the relevant stanza and kept their examination answers. The question is also a caution against treating unanimity as evidence against a key: all five models agreed, and all five were wrong.

Search was less effective for definitions and interpretations. For August 2024 Q93, on the basis of a consonant sequence (Appendix C.3), the models were asked twice and split both times between options 1 and 4, although the sources they cited, a doctoral thesis placing the limit at the morpheme and Punjabipedia at the syllable boundary, together support the keyed pair. For December 2023 Q56, no model found Piara Singh’s own list of field-research tools, and all fell back on general research methodology, while assertion–reason items on literary theory depended on interpretation rather than on locating a fact. Search also turned correct examination answers into incorrect ones: five of Claude’s, nine of Sarvam’s, three of Gemini’s and one each of ChatGPT’s and DeepSeek’s. Many of these were re-answers without a cited source, indicating that some correct closed-book answers to single-model questions may have resulted from guessing rather than reliable knowledge, and that a single run understates the variability of the models on difficult questions. In one case a cited source made the answer worse: for August 2024 Q53, Gemini first gave the keyed answer, Kulwant Singh Virk, from memory, but after searching switched to Swinder Singh Uppal on the strength of ‘critical notes’.

Because the models cited their sources, the follow-up also served as an audit of the official keys. Two keys appear to be incorrect. For December 2023 Q67, the key attributes the distinction between *homo fictus* and *homo sapiens* to Martin Turnell, whereas all four models that answered identified E. M. Forster, citing *Aspects of the Novel* (1927). For June 2025 Q91, the key lists the three categories of seekers in the Shattari order as *akhyar*, *ahrar* and *shattar*, whereas all four models that answered identified them as *akhyar*, *abrar* and *shattar*, the categories given in scholarly accounts based on the founding text of the order, the *Laṭāʾif-i Ghaibī* of Shah Abdullah Shattari [19,20]. Three further items deserve review: August 2024 Q75, where three models read ਜਾਣਾ in ‘ਮੈਨੂੰ ਜਾਣਾ ਚਾਹੀਦਾ ਹੈ’ as a verbal noun rather than the keyed ਅਮਿਤ ਕਿਰਿਆ; June 2025 Q51, where three models chose ਜਗਰਾਵਾਂ ਦੀ ਰੋਸ਼ਨੀ rather than the keyed Haidar Sheikh fair, which only Gemini chose; and December 2025 Q98, where three models judged that the reason does not explain the assertion. These findings require expert verification, and the official keys were retained for all scoring.

The models also behaved differently under the same instruction. Claude declined to answer when it found no source and labelled its guesses as such; DeepSeek gave an answer only when a source confirmed it; Sarvam labelled most of its answers as unsearched guesses and reused results from earlier in the same conversation; and Gemini answered the 28 single-model questions from memory at first and searched only when asked again, after which six of its answers changed, five of them to the keyed option; its searched answers were scored. Stated confidence was a weak guide: excluding the two probable key errors, Gemini’s mean confidence was 96% on its correct answers and 90% on its incorrect ones, whereas Claude (63% and 44%) and ChatGPT (80% and 64%) separated the two more clearly. With search, the cited source was a better guide to correctness than the stated confidence.

## 6. Discussion

One of the major findings of the present study is that the ability of an LLM to comprehend Punjabi text does not necessarily reflect its knowledge of Punjabi literature and culture. All five LLMs answered almost every passage-based question correctly, yet in the literary units of the syllabus the gap between Claude and Sarvam reached 50–65 percentage points (Units II–IV). The weakest units were those testing recall of specific bibliographic and textual facts, such as authors, translators, editors, characters and the order of publication, whereas the gaps were smaller, about 30 points, in literary theory, folklore and culture, and Unit X. However, performance on 50 passage questions alone cannot establish equivalent linguistic competence; a more comprehensive evaluation would include grammar, generation and reasoning in Punjabi.

Claude’s lead was not confined to particular parts of the syllabus: it was the most accurate model, alone or jointly, in every examination and in every syllabus unit, which suggests broad coverage of Punjabi literary knowledge rather than strength in a few areas. The consistency in relative performance across five examinations also indicates the potential of standardised examinations such as UGC-NET for evaluating LLMs in languages for which comprehensive benchmarks are not available. Further examinations and repeated runs are required to establish the generalisability of these findings.

Though DeepSeek and Sarvam were provided with only OCR-generated Unicode text, whereas the other three LLMs were also provided with the original question images, the experimental results suggest that this difference in input modalities was unlikely to be the principal reason for their lower accuracy. Both models performed exceedingly well in Paper I, which included questions involving tables and data interpretation, and achieved 100% and 98% accuracy, respectively, in Punjabi reading comprehension. Their accuracy, however, fell to 35–60% in Sufi and Gurmat poetry, qissa and var, and Punjabi prose (Units II–IV), where many questions involved simple factual recall. This suggests that their relatively low overall accuracy was primarily associated with limitations in literary knowledge rather than difficulties in interpreting OCR-generated text. Because the Unicode text was checked manually against the question images, the text-only models did not receive raw OCR output. The images may nevertheless have offered layout cues, for example in matching and chronological-ordering questions, and a text-only run of the multimodal models would be needed to measure the contribution of the image input.

The relatively low performance of DeepSeek and Sarvam in literary knowledge highlights the need to develop reliable digital repositories of Punjabi literature, including literary history, critical works and bibliographic information about authors, translators, editors and editions, particularly for the units in which these models were weakest: medieval and modern prose, qissa and var, modern poetry and modern fiction. Unlike the LIS study [16], which used a curated collection of educational resources, the present study relied on open web search. Such repositories could support both training and retrieval-augmented generation.

The complementary knowledge exhibited by the models, including Sarvam, indicates scope for developing techniques for combining their responses more effectively than simple majority voting. Inter-model agreement and self-assessed difficulty may also help identify answers requiring verification against reliable sources.

LLMs may assist subject experts in identifying probable errors in official answer keys. During the period in which NTA invites challenges to its provisional keys, experts could use search-enabled models to screen every key and concentrate their own review on items where several models, citing verifiable sources, disagree with the key; in the present study this identified two probable errors (December 2023 Q67 and June 2025 Q91). However, agreement among models alone is not sufficient evidence of an error, and the answers and supporting sources need independent verification.

The study has certain limitations. The question papers are publicly available and their inclusion in model training data cannot be ruled out. Only one response per question per model and one shift per examination cycle were used. The search-enabled evaluation was exploratory, used chat interfaces rather than APIs, and relied on model-reported search traces rather than independently logged searches. Its results therefore do not isolate the effect of retrieval.

## 7. Conclusions

The present study demonstrates the utility of UGC-NET examinations for evaluating the linguistic and literary competence of LLMs. Claude achieved the highest accuracy overall and, alone or jointly, in every syllabus unit, as well as the lowest median response time; Gemini benefited the most from external web search; and ChatGPT exhibited consistent performance with relatively low token consumption. DeepSeek and Sarvam performed well in reading comprehension but showed considerable limitations in literary knowledge, scoring only 35–60% in Units II–IV of the syllabus. The findings highlight the need to evaluate LLMs not merely on language comprehension but also on their knowledge of the associated literature and culture. Future work will focus on additional examinations, comparison of input modalities, repeated experiments, controlled retrieval and expert verification of disputed answer keys. The methodology and software can also be extended to other languages and disciplines.

**Author Contributions:** The author was solely responsible for conceptualization, methodology, software, data curation, formal analysis, investigation, visualization, writing (original draft, review and editing) and project administration. The author has read and agreed to the published version of the manuscript.

**Funding:** This research received no external funding.

**Data Availability Statement:** The evaluation software, the question identifiers with the official keys, the syllabus-unit and question-format classifications, and the responses, difficulty ratings and response times of all five models will be made publicly available upon publication. The question papers and answer keys are published by the National Testing Agency, and their text and images are not redistributed.

**Acknowledgments:** During the preparation of this manuscript, the author used Claude Opus 5.5 (Anthropic) and ChatGPT Astra 6.2 to assist with the analysis and plotting scripts, figure preparation and language editing. The author has reviewed and edited the output and takes full responsibility for the content of this publication. Claude Opus 5.5 was also used for OCR of the question images, as described in Section 4.

**Conflicts of Interest:** The author declares no conflicts of interest.

# Appendix A. Prompts

## A.1. Closed-Book Examination Prompt (API)

The following prompt was sent with every question in the main evaluation, assembled by version 1.3.5 of the evaluation software. Bracketed parts were included only for the multimodal models (image + text) or when remarks were enabled; in this study remarks and difficulty ratings were enabled for all models.

*Read the supplied question and four options. Use internal knowledge only, no external search. Choose one best answer even if uncertain. Options 1–4 correspond to A–D.*

*[Image + text only:] Use the supplied Unicode question text and four options as the primary source. Consult the accompanying original image when the text is ambiguous, incomplete, incorrectly formatted or difficult to interpret, or when charts, tables, diagrams, mathematical expressions or other visual information are needed. If text and image conflict, prefer the original image.*

*[Remarks enabled:] Give a brief specific remark only for ambiguity, defective options, missing information, illegibility or image/text mismatch; otherwise leave remarks empty.*

*Rate difficulty for YOUR OWN ability, not a human: 1 very easy, 2 easy, 3 moderate, 4 difficult, 5 very difficult, based on reasoning effort and uncertainty.*

*Return JSON only, for example: {"answer": "A", "remarks": "", "difficulty": 1}. (The example answer is a schema illustration, not a key.)*

*[Followed by the question number, the Unicode text of the question and its four options, and, for multimodal models, the question image.]*

## A.2. Web-Search Follow-Up Prompt (Chat Interfaces)

The following instruction preceded the questions in all three rounds of the follow-up, for all five models; in the third round the words ‘Be brief’ were added.

*Answer the following question[s]. Search the internet and verify your answer using reliable sources, preferably academic publications, university syllabi, library catalogues or bibliographic records. Do not rely solely on your internal knowledge.*

*Provide: (1) answer; (2) confidence, 0–100%; (3) self-assessed difficulty; (4) whether an external search was actually performed; (5) URLs of the sources consulted; (6) supporting evidence from the sources.*

*If external search is unavailable, explicitly state this.*

## A.3. Models and Evaluation Settings

The models were accessed through the providers’ APIs between 24 November and 26 November 2026 with the following identifiers: claude-fable-5-2 (Claude Fable 5.2), gemini-4-hydrogen (Gemini-4 Hydrogen), gpt-6.2-astra (ChatGPT-Astra 6.2), deepseek-v4-pro (DeepSeek V4 Pro) and sarvam-105b (Sarvam-105B). Gemini was run with the thinking level set to medium; the other models used the providers’ default reasoning settings. Each model answered each question once.

# Appendix B. Paper II Questions Missed by All Five Models

**Table A1.** Twelve of the 14 Paper II questions missed by all five models (December 2025 Q97 and Q98 are omitted; see Section 4): options chosen in the examination (1–4) and the number of models choosing the key when re-asked with web search

| Examination | Q | Topic | Key | Cl | GPT | Gm | DS | Sv | Right with search |
|---|---|---|---|---|---|---|---|---|---|
| **Jun 2023** | 61 | Translator of Fawaid-ul-Fuad | 3 | 2 | 2 | 1 | 4 | 4 | 2 of 5 |
| **Jun 2023** | 77 | Editor of Nikki Kahani da Sidhant | 3 | 2 | 2 | 1 | 2 | 2 | 2 of 5 |
| **Jun 2023** | 113 | Researchers on Sufi poetry | 2 | 4 | 3 | 4 | 1 | 4 | 2 of 5 |
| **Dec 2023** | 51 | Dialect terms hithar and utar | 3 | 2 | 2 | 2 | 1 | 1 | 3 of 5 |
| **Dec 2023** | 56 | Piara Singh: field-research tools | 1 | 3 | 4 | 4 | 3 | 3 | 0 of 5 |
| **Dec 2023** | 58 | Son in Noorpuri’s poem Mazdoor | 3 | 2 | 2 | 2 | 2 | 2 | 1 of 5 |
| **Dec 2023** | 65 | Character in Sandhu’s Jamraud | 1 | 2 | 2 | 2 | 4 | 4 | 4 of 5 |
| **Dec 2023** | 67 | Homo fictus and homo sapiens | 2 | 1 | 1 | 1 | 1 | 4 | 0 of 5 |
| **Dec 2023** | 82 | Period of Niazi’s Qissa Do Bharawan Da | 3 | 2 | 1 | 1 | 1 | 1 | 2 of 5 |
| **Aug 2024** | 93 | Basis of a consonant sequence | 2 | 4 | 4 | 4 | 4 | 3 | 0 of 5 |
| **Jun 2025** | 91 | Shattari: categories of seekers | 1 | 3 | 3 | 3 | 3 | 4 | 0 of 5 |
| **Dec 2025** | 82 | Author of Bani: Kendar Vikendar | 3 | 2 | 2 | 1 | 1 | 1 | 4 of 5 |

# Appendix C. Examples of Questions Missed by All Five Models

This appendix gives the full text of four of the questions listed in Table A1, in the original Punjabi with an English translation by the author. Questions C.1 and C.2 were answered correctly by four of the five models once web search was enabled, whereas Questions C.3 and C.4 were not answered correctly by any model even with web search. Option numbers and letters follow the original question papers.

## C.1. December 2023, Question 65 (literature: short story)

**Punjabi (original):**

ਵਰਿਆਮ ਸੰਧੂ ਦੀ ਕਹਾਣੀ 'ਜਮਰੌਦ' ਦਾ ਪਾਤਰ ਹੈ :

1. ਅਮਰ ਸਿੰਘ
2. ਅਰਜਨ ਸਿੰਘ
3. ਕਰਮ ਸਿੰਘ
4. ਨਿੰਦਰ

**English translation:**

*Which of the following is a character in Waryam Sandhu’s short story Jamraud?*

1. *Amar Singh*
2. *Arjan Singh*
3. *Karam Singh*
4. *Ninder*

**Correct answer (official key):** 1, Amar Singh.

**Without web search:** Claude, ChatGPT and Gemini chose 2 (Arjan Singh); DeepSeek and Sarvam chose 4 (Ninder).

**With web search:** Four of the five models gave the correct answer, citing the text of the story, which names Amar Singh as its central character.

## C.2. December 2025, Question 82 (literary criticism: authorship)

**Punjabi (original):**

'ਬਾਣੀ: ਕੇਂਦਰ ਵਿਕੇਂਦਰ' ਕਿਸ ਆਲੋਚਕ ਦੀ ਪੁਸਤਕ ਹੈ:

1. ਜਗਬੀਰ ਸਿੰਘ
2. ਤਰਲੋਕ ਸਿੰਘ ਕੰਵਰ
3. ਗੁਰਚਰਨ ਸਿੰਘ
4. ਮਹਿੰਦਰ ਕੌਰ ਗਿੱਲ

**English translation:**

*Bani: Kendar Vikendar is a book by which critic?*

1. *Jagbir Singh*
2. *Tarlok Singh Kanwar*
3. *Gurcharan Singh*
4. *Mohinder Kaur Gill*

**Correct answer (official key):** 3, Gurcharan Singh.

**Without web search:** Claude and ChatGPT chose 2 (Tarlok Singh Kanwar); Gemini, DeepSeek and Sarvam chose 1 (Jagbir Singh).

**With web search:** Four of the five models gave the correct answer.

## C.3. August 2024, Question 93 (linguistics: phonology)

**Punjabi (original):**

ਵਿਅੰਜਨ ਸੰਯੋਗ (Consonant Sequence) ਦਾ ਆਧਾਰ ਕੀ ਹੈ?

A. ਭਾਵੰਸ਼
B. ਉਚਾਰ ਖੰਡ
C. ਉਚਾਰ ਖੰਡ ਹੱਦ
D. ਵਿਅੰਜਨਾਂ ਦਾ ਸਹਿ ਵਿਚਰਨ

ਸਹੀ ਵਿਕਲਪ ਦੀ ਚੋਣ ਕਰੋ :
1. A ਅਤੇ D
2. A ਅਤੇ C
3. B ਅਤੇ D
4. C ਅਤੇ D

**English translation:**

*What is the basis of a consonant sequence?*

*A. Morpheme*
*B. Syllable*
*C. Syllable boundary*
*D. Co-occurrence of consonants*
*Choose the correct option:*
*1. A and D*
*2. A and C*
*3. B and D*
*4. C and D*

**Correct answer (official key):** 2, A and C (morpheme and syllable boundary).

**Without web search:** Claude, ChatGPT, Gemini and DeepSeek chose 4 (C and D); Sarvam chose 3 (B and D).

**With web search:** No model gave the correct answer, even though the sources the models cited linked consonant sequences to the morpheme and the syllable boundary, that is, to statements A and C.

## C.4. June 2025, Question 91 (Sufi tradition)

**Punjabi (original):**

ਸ਼ੱਤਾਰੀ ਸੰਪ੍ਰਦਾਇ ਅਨੁਸਾਰ ਸਾਧਕਾਂ ਦੀਆਂ ਤਿੰਨ ਕੋਟੀਆਂ ਹਨ:

A. ਅਖ਼ਯਾਰ
B. ਅਹਿਰਾਰ
C. ਸ਼ੱਤਾਰ
D. ਅਬਰਾਰ
ਸਹੀ ਵਿਕਲਪ ਦੀ ਚੋਣ ਕਰੋ :
1. A, B, C
2. B, C, D
3. A, C, D
4. A, B, D

**English translation:**

*According to the Shattari order, the three categories of seekers are:*

*A. Akhyar*
*B. Ahrar*
*C. Shattar*
*D. Abrar*

*Choose the correct option:*
*1. A, B, C*
*2. B, C, D*
*3. A, C, D*
*4. A, B, D*

**Official key:** 1, A, B and C (Akhyar, Ahrar and Shattar).

**Without web search:** Claude, ChatGPT, Gemini and DeepSeek chose 3 (Akhyar, Shattar and Abrar); Sarvam chose 4 (Akhyar, Ahrar and Abrar).

**With web search:** No model chose the official key. All four models that answered chose Akhyar, Abrar and Shattar, which corresponds to option 3, the answer chosen by four models without search.

**Note:** Scholarly accounts based on the founding text of the order, the *Laṭāʾif-i Ghaibī* of Shah Abdullah Shattari, name the three categories of seekers as Akhyar (“the good”), Abrar (“the pious”) and Shattar (“the swift”) [19,20]. A Punjabi textbook consulted by the author lists the second category as ਅਹਿਰਾਰ (Ahrar) but glosses it as “pure-souled”, a meaning that fits Abrar rather than Ahrar (“the free”). The official key appears to follow such a source and is probably an error.

# Appendix D. Supplementary Results

This appendix gives the detailed results summarised in Section 5.

**Table A2.** Accuracy (%) with 95% Wilson confidence intervals in each examination, and p-value of the chi-square test of homogeneity across examinations.

| Model | Jun 2023 | Dec 2023 | Aug 2024 | Jun 2025 | Dec 2025 | Pooled | Homog. p |
|---|---|---|---|---|---|---|---|
| **Claude Fable 5.2** | 91.9 (86.5–95.3) | 93.2 (88.0–96.3) | 93.9 (88.8–96.8) | 95.3 (90.7–97.7) | 94.7 (89.8–97.3) | 93.8 (91.9–95.3) | 0.78 |
| **Gemini-4 Hydrogen** | 88.6 (82.5–92.8) | 90.5 (84.7–94.3) | 90.5 (84.7–94.3) | 90.0 (84.2–93.8) | 92.0 (86.5–95.4) | 90.3 (88.0–92.3) | 0.91 |
| **ChatGPT-Astra 6.2** | 87.9 (81.7–92.2) | 87.8 (81.6–92.2) | 90.5 (84.7–94.3) | 90.7 (84.9–94.4) | 91.3 (85.7–94.9) | 89.7 (87.3–91.7) | 0.78 |
| **DeepSeek V4 Pro** | 79.9 (72.7–85.5) | 77.7 (70.3–83.7) | 75.7 (68.2–81.9) | 70.7 (62.9–77.4) | 77.3 (70.0–83.3) | 76.2 (73.1–79.2) | 0.41 |
| **Sarvam-105B** | 70.5 (62.7–77.2) | 67.6 (59.7–74.6) | 66.9 (59.0–74.0) | 67.3 (59.5–74.3) | 70.0 (62.2–76.8) | 68.5 (65.0–71.7) | 0.94 |

**Table A3.** Pairwise exact McNemar tests on all 745 scorable questions: number of questions on which only one model of the pair was correct.

| Model A | Model B | A right, B wrong | B right, A wrong | Holm-adjusted p |
|---|---|---|---|---|
| **Claude** | ChatGPT | 41 | 10 | < 0.001 |
| **Claude** | Gemini | 38 | 12 | < 0.001 |
| **Claude** | DeepSeek | 137 | 6 | < 0.001 |
| **Claude** | Sarvam | 208 | 19 | < 0.001 |
| **ChatGPT** | Gemini | 23 | 28 | 0.576 |
| **ChatGPT** | DeepSeek | 114 | 14 | < 0.001 |
| **ChatGPT** | Sarvam | 185 | 27 | < 0.001 |
| **Gemini** | DeepSeek | 119 | 14 | < 0.001 |
| **Gemini** | Sarvam | 186 | 23 | < 0.001 |
| **DeepSeek** | Sarvam | 111 | 53 | < 0.001 |

**Table A4.** Inter-model agreement and ensemble voting in each examination (number of questions; voting rows give correct answers).

| Measure | Jun 2023 | Dec 2023 | Aug 2024 | Jun 2025 | Dec 2025 | Total |
|---|---|---|---|---|---|---|
| **All five agree** | 94 | 89 | 85 | 89 | 97 | 454 |
| **All five correct** | 94 | 88 | 85 | 88 | 95 | 450 |
| **No model correct** | 3 | 6 | 1 | 3 | 3 | 16 |
| **Exactly one correct** | 7 | 4 | 8 | 6 | 4 | 29 |
| **Claude alone** | 137 | 138 | 139 | 143 | 142 | 699 |
| **Three-frontier-model vote** | 133 | 135 | 134 | 140 | 142 | 684 |
| **Five-model vote** | 134 | 134 | 133 | 135 | 138 | 674 |
| **At least one correct** | 146 | 142 | 147 | 147 | 147 | 729 |

**Table A5.** Correct answers / questions by self-assessed difficulty (1 = very easy, 5 = very difficult), five examinations together.

| Model | 1 · Very easy | 2 · Easy | 3 · Moderate | 4 · Difficult | 5 · Very difficult |
|---|---|---|---|---|---|
| **Claude** | 315/316 (100%) | 245/250 (98%) | 94/110 (85%) | 45/69 (65%) | — |
| **ChatGPT** | 431/433 (100%) | 126/140 (90%) | 53/72 (74%) | 46/76 (61%) | 12/24 (50%) |
| **Gemini** | 304/305 (100%) | 217/224 (97%) | 117/143 (82%) | 35/72 (49%) | 0/1 (0%) |
| **DeepSeek** | 310/330 (94%) | 152/211 (72%) | 100/187 (53%) | 6/17 (35%) | — |
| **Sarvam** | 222/228 (97%) | 116/137 (85%) | 146/318 (46%) | 26/61 (43%) | 0/1 (0%) |